\RequirePackage[T1]{fontenc}
\documentclass[letterpaper,10pt,conference]{ieeeconf}
\IEEEoverridecommandlockouts
\usepackage{amsmath,amssymb}
\usepackage{mathptmx}
\usepackage{graphicx,booktabs,array}
\usepackage{cite}
\usepackage{comment}

\makeatletter
\let\NAT@parse\undefined
\makeatother

\usepackage{hyperref}
\usepackage{cleveref}

\ifdefined\pdfminorversion
\fi
\hypersetup{hidelinks,pdftitle={Who Controls What in Human-Robot Manipulation?
A Framework and Study of Shared Control},
  pdfauthor={},pdfsubject={ACC 2027 regular contributed paper},
  pdfkeywords={autonomy levels, manipulation, human-robot interaction}}

\title{\LARGE\bf Who Controls What in Human-Robot Manipulation? \\A Framework and Study of Shared Control }
\author{%
Yifan Sun$^{1,*}$,
Yikuan Fang$^{1,*}$,
Yuanliu Huang$^{1}$,\\
Lesong Jia$^{2}$,
Na Du$^{2}$,
and Changliu Liu$^{1}$%
\thanks{\raggedright$^{*}$ These authors contributed equally}%
\thanks{\raggedright$^{1}$ Carnegie Mellon University,
Pittsburgh, PA, USA. Emails: \texttt{\{yifansu2, yikuanf, yuanliuh, cliu6\}@andrew.cmu.edu}.}%
\thanks{\raggedright$^{2}$
University of Pittsburgh, Pittsburgh, PA, USA. Emails: \texttt{\{lej50,  na.du\}@pitt.edu}.}%
\thanks{\raggedright This study was approved by the Carnegie Mellon
University Institutional Review Board
(Study ID: STUDY2024\_00000445).
All participants provided informed consent before participation.}%
}

\begin{document}
\maketitle
\thispagestyle{empty}
\pagestyle{empty}
\begin{abstract}
As robots become more intelligent, human commands can shift from low-level motion guidance to high-level semantic instructions specifying desired outcomes. This shift raises three questions: How much detail do users choose to provide? What do they teach the robot? What information do they need in return? We examine these questions through three aspects of human--robot interaction: command granularity, teaching, and execution feedback. For robotic manipulation, we define four autonomy levels ranging from direct motion guidance to task-level goals and implement them in SHARE (Safe Human--Robot Collaboration under Augmented Reality Environment), an augmented reality platform that supports grasp teaching and visual execution feedback. An exploratory retrospective analysis of 96 sorting trials involving 24 participants shows that users frequently combined direct control with bounded task autonomy. Taught grasp parameters were subsequently used in autonomous execution. Interviews further revealed that participants valued grasp teaching when they anticipated reuse and appreciated visual feedback for understanding the robot's current and upcoming actions. These findings inform the design of shared-control interfaces that support commanding, teaching, and supervising robots across different autonomy levels. The project website and source code are available at \url{https://intelligent-control-lab.github.io/share/}.
\end{abstract}
\section{Introduction}
\label{sec:introduction}
\begin{figure*}[t]
\vspace*{6pt}
\centering
\includegraphics[width=\textwidth]{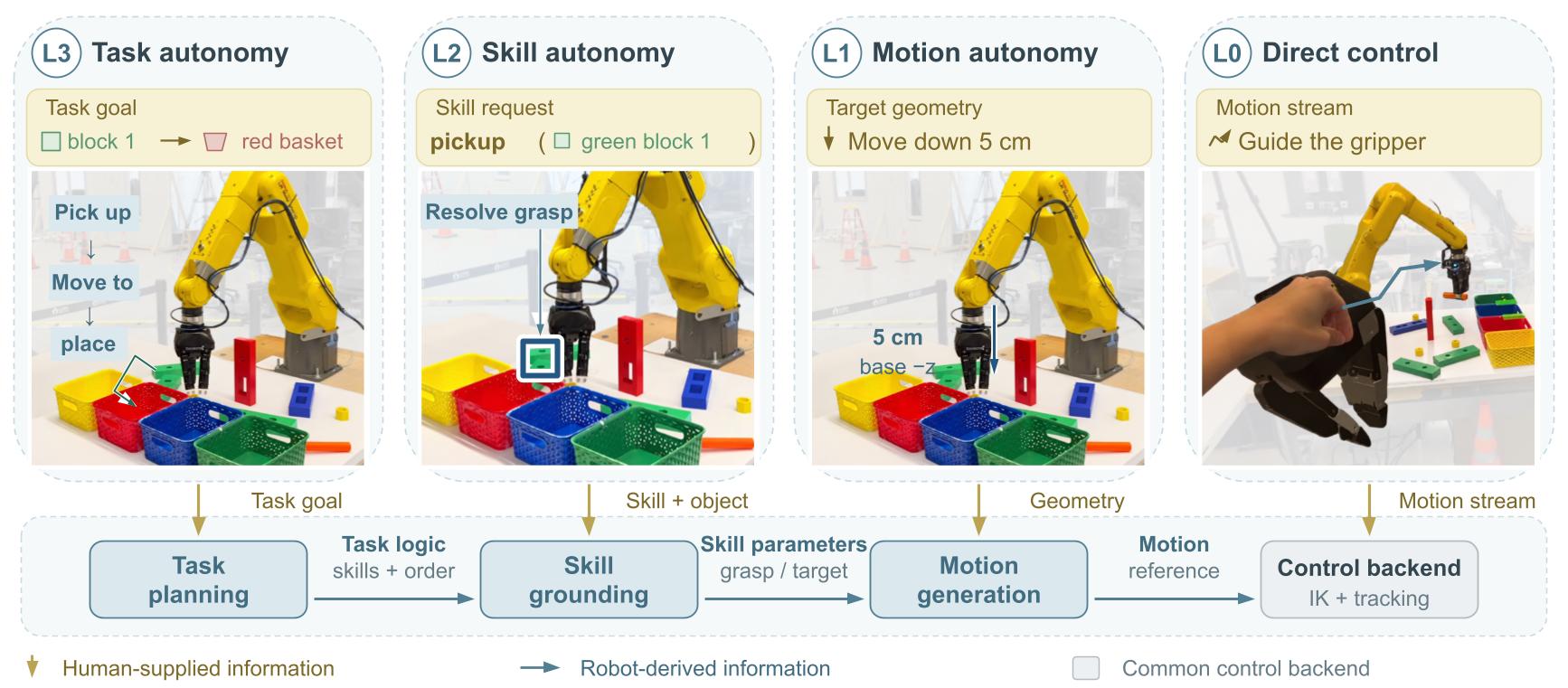}
\caption{Four autonomy levels illustrated for a common manipulation goal,
ordered L3 to L0. Human commands enter task planning, skill
grounding, motion generation, or the common control backend. Blue arrows show robot-derived information; all paths share inverse kinematics (IK) and tracking. Recorded SHARE views illustrate the examples. The analyzed study exposed L0 and bounded L3 commands.}
\label{fig:teaser}
\end{figure*}

Robots are physical agents that translate human commands into actions. As robots become more intelligent, the ways people control them can expand from continuous motion guidance and detailed waypoint adjustments to semantic instructions specifying actions or desired outcomes. In manipulation, an operator may guide the gripper directly, specify a target pose, request an object-specific skill, or ask the robot to complete a placement task. These alternatives offer different ways to combine human input with robot autonomy. Understanding how operators use and choose among them is important for designing shared-control systems that accommodate both robot capabilities and human needs.

The semantic interface between humans and robots extends beyond the commands used to initiate an action. It also includes how operators teach missing execution information and how robots communicate their interpretation and behavior back to the operator. For example, a robot may understand a placement goal but lack a suitable grasp. The operator can guide the manipulation directly or teach a grasp that supports subsequent goal-level commands. Teaching can therefore change the detail required in future instructions, with its value depending on the effort involved and opportunities for reuse. In the reverse direction, feedback about recognized commands, planned actions, and execution progress helps operators understand what the robot intends to do and decide whether to intervene. Understanding shared-control use thus requires considering command granularity together with teaching and robot-to-human feedback.

Prior work describes human–robot autonomy through function allocation~\cite{parasuraman2000model,beer2014toward} and offers manipulation interfaces ranging from direct guidance to task-level authoring~\cite{leeper2012strategies,senft2021task}. A less understood aspect is \textit{how operators use different command granularities together with opportunities to teach the robot and how execution feedback affects that choice}. We view these exchanges as a semantic interface connecting human intent, robot knowledge, and execution. Advances in vision–language–action models~\cite{kim2025openvla} and in-context robot learning~\cite{sridhar2025ricl} make this issue increasingly relevant by enabling robots to act on language instructions and use contextual demonstrations. As robot capabilities expand, interface design must address both the detail users provide and the information robots return to support supervision. We examine these dimensions through a framework of manipulation commands and a study of their use alongside grasp teaching and visual feedback.

We characterize the command dimension of this semantic interface through four shared-control levels: direct control (L0), motion autonomy (L1), skill autonomy (L2), and task autonomy (L3). As illustrated in \Cref{fig:teaser}, operators specify continuous gripper motion, geometric targets, semantic skill requests, or task goals, respectively. Each level leaves different execution details for the robot to determine through motion generation, skill grounding, and task planning. 

We instantiate the framework in SHARE (Safe Human–Robot Collaboration under Augmented Reality Environment), an augmented reality manipulation platform supporting all four levels, together with grasp teaching and visual execution feedback. We examine how operators use available control methods through an exploratory retrospective analysis of 96 sorting trials from 24 participants. The study focuses on direct control and bounded task autonomy, with configurations that progressively add task commands, grasp teaching, and execution overlays. Recorded workflows show how operators combine detailed motion guidance with goal-level commands and how taught grasps enter subsequent autonomous attempts. Interviews complement these observations with users' considerations about command choice, teaching effort, anticipated reuse, and feedback. 

The contributions of this paper are:
\begin{enumerate}
    \item SHARE, an augmented reality platform for human--robot
    manipulation that organizes commands into four levels of
    granularity, from direct motion guidance to task goals, and
    integrates grasp teaching and execution feedback to support
    commanding, teaching, and supervising the robot.

    \item An exploratory study of 24 participants across 96 sorting
    trials, characterizing how operators combine direct control
    and task autonomy, how taught grasp parameters enter subsequent
    execution attempts, and the considerations users report
    concerning command choice, teaching, and feedback.
\end{enumerate}

\section{Related Work}
\label{sec:related}

\subsection{Command Interfaces, Teaching, and Feedback}

Prior manipulation interfaces have explored adjustable control
levels~\cite{muszynski2012adjustable}, assisted grasp
selection~\cite{leeper2012strategies}, and user-authored action
sequences for autonomous execution~\cite{senft2021task}.

Language-based systems expand these command possibilities.
SayCan selects executable skills using language and
affordances~\cite{ichter2023saycan}, while OpenVLA predicts robot
actions from visual observations and language
instructions~\cite{kim2025openvla}.
More recently, $\pi_{0.7}$ accepts subtask instructions from
either a human coach or a learned high-level
policy~\cite{pi2026pi07}.
RICL and ContextFlow support execution conditioned on
demonstrations supplied as
context~\cite{sridhar2025ricl,ding2026contextflow}.
These approaches motivate describing command granularity
independently of model architecture, according to which
execution decisions the operator supplies.

Teaching and feedback support this interaction beyond the
initial command. Learning from demonstration provides methods
for acquiring behaviors and task
parameters~\cite{ravichandar2020recent}, while augmented reality
supports spatial communication and robot
programming~\cite{suzuki2022augmented,qiu2020human}.
SHARE combines bounded symbolic commands, teaching of grasp
parameters for existing skills, and visual execution feedback.
Our framework describes command granularity alongside teaching
and execution feedback within a common semantic interface.

\subsection{Shared Control and User Choice}

Shared-control methods coordinate human input and autonomous
assistance through intent-based policy
blending~\cite{dragan2013policy}, assistance under goal
uncertainty~\cite{javdani2015shared}, mutual
adaptation~\cite{nikolaidis2017human}, and user corrections during
execution~\cite{hagenow2021corrective}.
These approaches describe how assistance is delivered within
an interaction; our focus is the level of detail at which
operators explicitly command manipulation.

Task performance alone does not explain interface preference.
Javdani et al.\ reported mixed preferences despite improved
efficiency, reflecting different priorities for speed and
control authority~\cite{javdani2015shared}.
Studies of input mapping and control devices identify effects
on workload, usability, and sense of
control~\cite{rajapakshe2025giving,ghosh2026input}.
Feedback studies also report task-dependent preferences for
information detail~\cite{belsare2026thinking}.
These findings motivate examining command use alongside
users' reported considerations and the conditions of execution.

In SHARE, missing grasp knowledge can constrain which commands
are executable, so observed use cannot be interpreted as
preference alone.
We complement prior comparisons by examining how operators
combine direct control and bounded task autonomy within
workflows, how taught grasp parameters enter subsequent
execution attempts, and what users report about teaching
effort, anticipated reuse, and feedback.

\section{Problem Formulation}
\label{sec:framework}

We consider a human operator directing a robot to complete
pick-and-place tasks in a shared workspace. The robot has an
available skill inventory $\mathcal{S}$ and execution knowledge
$\mathcal{K}$, including object poses and grasp parameters.
The semantic interface supports three forms of interaction:
commands that specify the desired behavior at different levels
of detail, teaching that supplies execution knowledge, and
feedback that communicates the robot's interpretation and
execution state. Together, these allow the operator to command,
teach, and supervise the robot throughout a task.

\subsection{Four Autonomy Levels}

We organize commands by the execution details supplied by the
human and those determined by the robot. Three execution
components define this distinction: \emph{motion generation}
produces nominal movement; \emph{skill grounding} determines
the scene-dependent parameters of a selected skill; and
\emph{task planning} selects and orders skills to achieve a goal.
For a given command and skill inventory, we represent the
source of these decisions as
\begin{equation}
\mathbf{a}=(a_{\mathrm{M}},a_{\mathrm{G}},a_{\mathrm{P}}),
\qquad a_i\in\{\mathrm{H},\mathrm{R}\},
\label{eq:allocation}
\end{equation}
where $H$ and $R$ indicate that an execution decision is
supplied by the human or determined by the robot, respectively. This representation defines four
canonical command levels, from continuous motion guidance to
task goals. The levels describe command granularity rather
than task performance or execution reliability.

\textbf{L0: Direct control}
($\mathbf{a}=(\mathrm{H},\mathrm{H},\mathrm{H})$).
The human selects and orders actions, supplies the required
geometry, and continuously guides motion. The robot implements
this guidance through input mapping, inverse kinematics (IK),
and tracking.

\textbf{L1: Motion autonomy}
($\mathbf{a}=(\mathrm{R},\mathrm{H},\mathrm{H})$).
The human selects and orders actions and specifies geometric
targets or displacements. The robot generates the motion
needed to execute these commands.

\textbf{L2: Skill autonomy}
($\mathbf{a}=(\mathrm{R},\mathrm{R},\mathrm{H})$).
The human selects and orders skills and supplies semantic
arguments, such as objects or destinations. The robot resolves
these arguments into scene-dependent execution parameters
using its available knowledge and generates the required motion.

\textbf{L3: Task autonomy}
($\mathbf{a}=(\mathrm{R},\mathrm{R},\mathrm{R})$).
The human specifies a task goal. The robot selects and orders
available skills, resolves their execution parameters, and
generates the required motion. Execution remains bounded by
the robot's skill inventory and knowledge. Selecting and
ordering skills constitutes task planning; executing the fixed
internal steps of a selected skill does not.

For example, an operator can guide the gripper continuously
at L0, request a geometric displacement at L1, select
\texttt{pickup} for a named object at L2, or specify placement
in a named basket at L3. These levels concern command meaning
and are independent of whether the command is conveyed through
speech, gestures, or graphical input.

\subsection{Teaching}

Teaching allows operators to supply reusable execution
knowledge $\mathcal{K}$, such as object-relative grasp
parameters for existing skills in $\mathcal{S}$. This connects
detailed human guidance with subsequent skill- or task-level
commands, reducing the need to specify the same geometry
repeatedly. Operators can therefore complete a manipulation
directly or invest effort in teaching for anticipated reuse.

\subsection{Feedback}

Feedback communicates the robot's interpretation of commands,
planned actions, and execution state. It supports operators
in monitoring progress and deciding when to intervene.
SHARE provides visual feedback through command and state
displays and workspace overlays. Its usefulness depends on
the operator's information needs, task familiarity, and the
clarity of the presentation.

\subsection{Study Objectives}

We aim to integrate four command levels with teaching and
feedback in a common manipulation platform and examine how
operators use these capabilities. The study focuses on L0
direct control and bounded L3 task autonomy, characterizing
their combined use, subsequent execution with taught grasps,
and users' reported considerations about command choice,
teaching, and feedback. Observed command use is interpreted
in the context of available robot knowledge and interface
capabilities.

\section{SHARE: Mapping Commands to Execution}
\label{sec:system}
\begin{figure*}[t]
\vspace*{6pt}
\centering
\includegraphics[width=\textwidth]{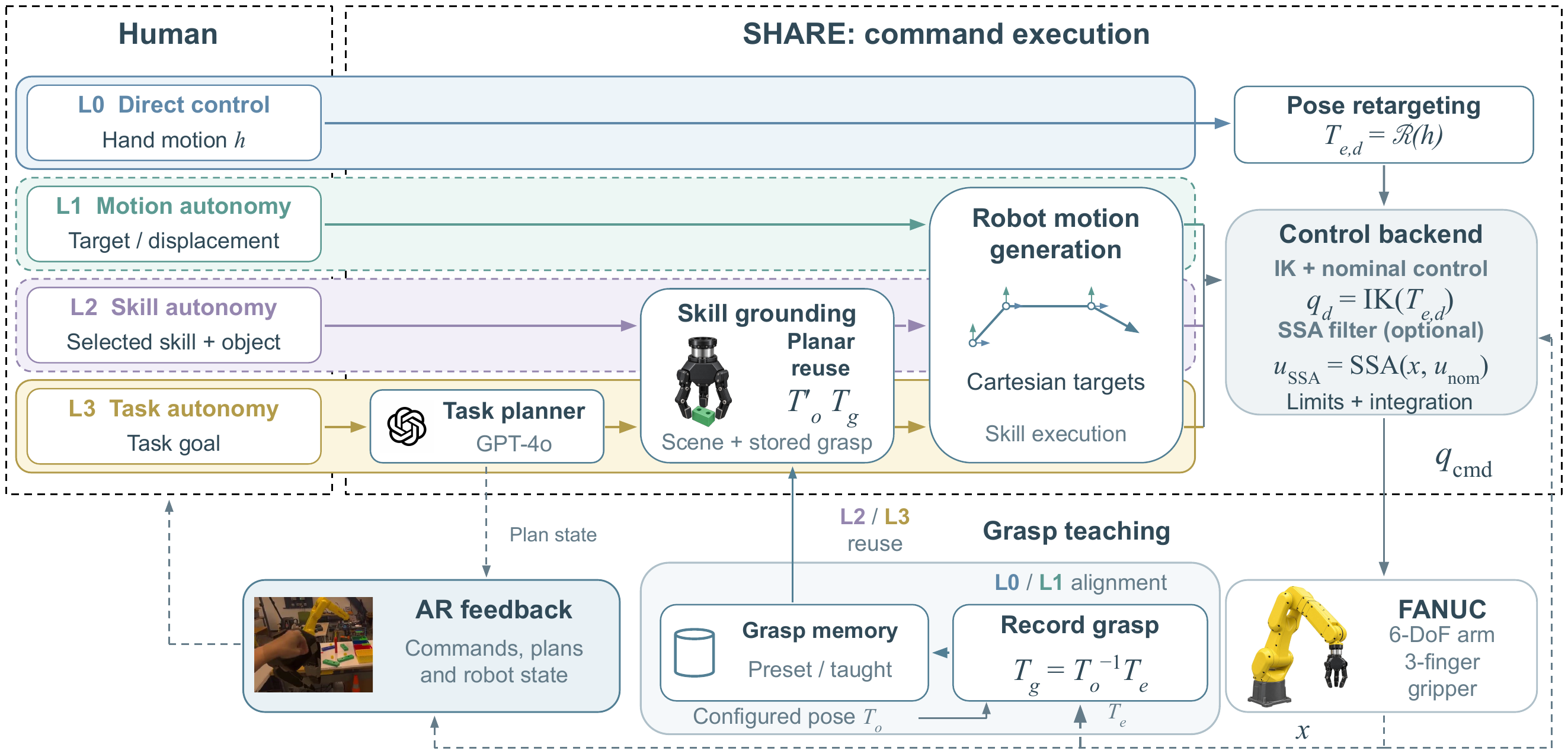}
\caption{SHARE's semantic interface integrates command execution,
grasp teaching, and visual feedback. Dashed L1/L2 lanes denote platform capabilities outside the study's exposed L0/bounded-L3 commands. Hand input $h$ is retargeted by $\mathcal{R}$ to a desired gripper pose $T_{e,d}$; IK yields joint target $q_d$. The state $x$ informs feedback and SSA, which filters nominal joint jerk $u_{\rm nom}$ before limits and integration produce joint-position command $q_{\rm cmd}$. Teaching stores $T_g=T_o^{-1}T_e$, with object and gripper poses $T_o,T_e$ in the robot frame. Reuse as $T'_oT_g$ applies only to planar target objects (Section~\ref{sec:teaching}). SSA is optional and does not guarantee constraints for the complete pipeline (Section~\ref{sec:common_control}).}
\label{fig:architecture}
\end{figure*}

\subsection{Platform Overview}

SHARE combines a six-degree-of-freedom (DoF) FANUC manipulator and three-finger gripper, an Apple Vision Pro AR interface, and a PC controller. Object and basket poses are configured during scene setup and visually aligned with the workspace.

SHARE supports commands at all four autonomy levels (L0--L3),
as shown in Fig.~\ref{fig:architecture}. For L2 skill execution,
required parameters, such as object-specific grasp parameters,
must first be preset or acquired through teaching. The robot
combines these stored parameters with the configured scene
information to ground the requested skill. The same grounding
mechanism supports skills selected and sequenced by the robot
during L3 task execution. The recorded study exposed L0 and bounded L3 commands; it did not evaluate separate L1/L2 access.

\subsection{Command Interface}

During direct control (L0), hand translation continuously
updates the Cartesian gripper target. In the available
direct-control implementation, gripper roll and pitch remain
fixed, while wrist input determines yaw. Geometric commands
(L1) specify a finite target or displacement, leaving the
robot to generate the motion required to execute it.

Skill commands (L2) identify an available skill and its
semantic arguments, such as requesting \texttt{pickup} for a
green block. Task commands (L3) instead specify a desired
outcome, such as placing a green block in the red basket,
leaving skill selection and sequencing to the robot.

Pinch gestures select enabled interface modes and operate
the gripper. For spoken commands, the interface displays
recognized instructions for user confirmation. The stop
function holds the robot's position, after which users can
resume direct control.

\subsection{Task Planning and Skill Execution}

SHARE provides \texttt{move\_to}, \texttt{pickup}, and \texttt{place}. L2 commands supply a selected skill and semantic arguments. For L3, GPT-4o receives the instruction, configured scene, and skill inventory and proposes a sequence. The execution layer grounds skills using named object poses and stored grasps; missing parameters can cause rejection. Approach, gripper, wait, retreat, and final home motions implement the selected skills, rather than constituting task planning themselves.

\subsection{Grasp Teaching and Reuse}
\label{sec:teaching}

Grasp teaching records parameters from an object pose and an
aligned gripper pose. L0 guidance or L1 geometry can establish
the alignment; the study used L0. Let $T_o$
and $T_e$ denote the object and gripper poses in
the robot frame. The object-relative grasp pose is
\begin{equation}
T_g=T_o^{-1}T_e.
\label{eq:grasp}
\end{equation}
The relative translation and extrinsic $xyz$ Euler angles
are stored as grasp parameters and propagated to objects
in matching categories.

During reuse, the target object's pose transforms the stored
relative translation into the robot frame. The implementation
retains the stored roll and pitch and adds the target object's
yaw to the stored yaw. Numerical checks found this calculation
equivalent to $T'_oT_g$ for planar objects
with zero roll and pitch. The conversion and reuse conventions
do not support general three-dimensional rotations, and these
numerical checks do not establish physical grasp reliability.

Teaching updates parameters for existing skills. The resulting
grasp knowledge is available both to subsequent L2 skill
requests and to skills selected during L3 task execution.

\subsection{Common Control and Safety Filtering}
\label{sec:common_control}

All command levels share a common control backend. Inverse kinematics (IK) maps the desired Cartesian pose $T_{e,d}$ to a joint target $q_d$, and the nominal controller computes the joint jerk command $u_{\rm nom}$. In \Cref{fig:architecture}, $x$ represents the controller state and the configured scene state. A safety filter adjusts $u_{\rm nom}$ as needed to avoid self-collisions and collisions with objects in the configured scene.

The Safe Set Algorithm (SSA) provides a local filtering
principle that modifies nominal control to satisfy a
safety-index constraint~\cite{liu2014control}.
For control-affine dynamics $\dot{x}=f(x)+g(x)u$, let
$\phi(x)$ be a designed safety index whose time derivative
depends on the control input. The standard SSA formulation is
\begin{equation}
\begin{aligned}
u_{\rm SSA}
&=\underset{u}{\operatorname{argmin}}\;
  \frac{1}{2}\|u-u_{\rm nom}\|_2^2\\
\text{s.t.}\quad
&\dot{\phi}(x,u)\leq-\eta
  \quad\text{if }\phi(x)\geq0,
\end{aligned}
\label{eq:ssa}
\end{equation}
where $\dot{\phi}(x,u)=\nabla\phi(x)^\top[f(x)+g(x)u]$
and $\eta>0$ specifies the required decrease of the safety
index. When $\phi(x)<0$, the constraint is inactive and
$u_{\rm SSA}=u_{\rm nom}$. When $\phi(x)\geq0$ and the
constraint is feasible, the optimization returns the closest
input satisfying it.

In SHARE, the optional SSA-based correction operates on nominal
joint jerk, expressed in radians per second cubed. With SSA
disabled, nominal jerk passes through unchanged. Componentwise
limits and integration subsequently produce the transmitted
joint-position commands $q_{\rm cmd}$.

Equation~\eqref{eq:ssa} summarizes the standard continuous-time
filtering principle. An offline check of SHARE's complete
command pipeline identified a test-constraint violation, so we
do not claim a constraint-satisfaction guarantee for the
transmitted commands. This implementation limitation does not
establish that a violation occurred during the user study.

\subsection{AR Execution Feedback}

The AR interface presents mode controls, recognized speech, and dialogue or plan state. Additional overlays expose modeled objects and baskets, goals, and current execution targets. Modeled grasped objects can follow the gripper. These displays support inspection of interpreted commands and supervision of execution.

\section{Study and Retrospective Methods}
\label{sec:evaluation}

To address the study objectives, we retrospectively examine
recorded command use and participants' reported strategies
in a sorting study using SHARE. Trial logs describe how direct control and task execution
were combined and how acquired grasp information entered later
execution attempts. Interviews describe participants' experiences
and expectations concerning command strategies, teaching effort,
and execution feedback. The analysis is exploratory.

\subsection{Study Design and Procedure}
\begin{figure*}[t]
\vspace*{6pt}
\centering
\begin{minipage}[t]{.48\textwidth}
\centering
\includegraphics[width=\linewidth]{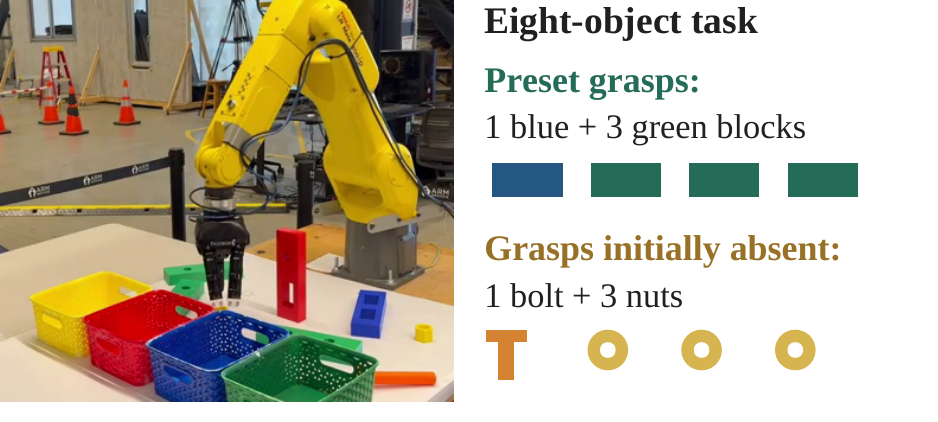}
\par\smallskip{\small (a) Workspace and initial grasp support.}
\end{minipage}\hfill
\begin{minipage}[t]{.48\textwidth}
\centering
\includegraphics[width=\linewidth]{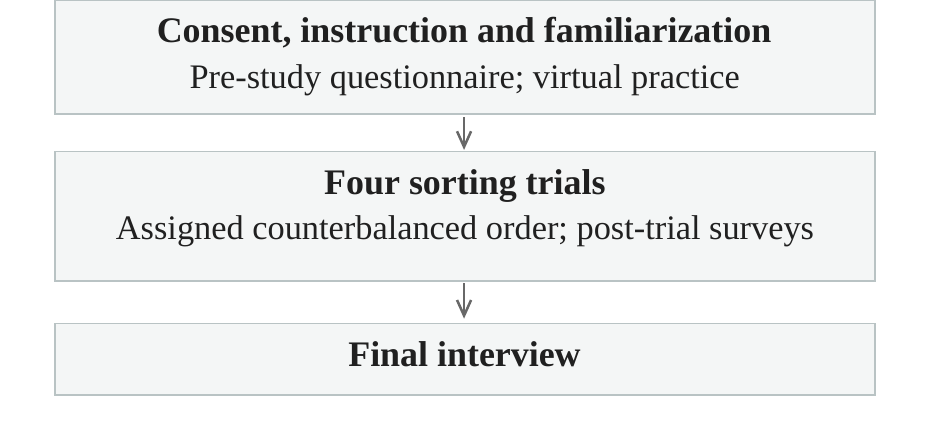}
\par\smallskip{\small (b) Study procedure.}
\end{minipage}
\caption{Sorting study context. (a) Authentic recorded robot view with a schematic inventory of the eight objects, not a reconstruction of their positions. Blocks had preset grasps; the bolt and nuts initially lacked them. Scene poses were configured, not inferred by general online perception. (b) Four trials followed assigned configuration orders; SSA remained fixed within each participant.}
\label{fig:setup}
\end{figure*}

The study used four cumulative configurations of SHARE
(Table~\ref{tab:configurations}). Configuration A provided direct
control; B added bounded verbal task commands; C added grasp
teaching; and D added scene and execution overlays. Direct control
remained available throughout. These configurations compare
bundles of command capabilities and execution support; they do
not constitute separate experimental conditions for all four
autonomy levels.

\begin{table}[t]
\vspace*{6pt}
\centering
\caption{Cumulative study configurations. All configurations
retain direct control; SSA is varied separately.}
\label{tab:configurations}
\small
\setlength{\tabcolsep}{3.5pt}
\begin{tabular}{@{}
    >{\raggedright\arraybackslash}p{.60\columnwidth}
    cccc
@{}}
\toprule
Capability & A & B & C & D \\
\midrule
Direct control (L0)
& Yes & Yes & Yes & Yes \\
Bounded task commands (L3)
& -- & Yes & Yes & Yes \\
Grasp teaching
& -- & -- & Yes & Yes \\
Additional scene and execution overlays
& -- & -- & -- & Yes \\
\bottomrule
\end{tabular}
\end{table}

The study comprised 96 sorting trials from 24 participants.
Each trial involved placing eight objects into four colored
baskets: one blue block, three green blocks, one orange bolt,
and three yellow nuts. At the start of every trial, stored grasp
parameters were available for the blocks but absent for the bolt
and nuts. Configuration B could not acquire these missing
parameters, whereas C and D enabled teaching. Direct handling
could therefore be required for unsupported objects or to acquire
their grasps. An obstacle introduced additional motion
constraints (Fig.~\ref{fig:setup}).

The procedure included consent, a pre-study questionnaire,
instruction, virtual familiarization, four sorting trials with
post-trial questionnaires, and a final interview. To reduce order effects, the planned design combined four
counterbalanced configuration orders (ABDC, BCAD, CDBA, and
DACB) with two SSA settings (enabled or disabled), yielding
eight assignment groups. SSA remained fixed across each
participant's four trials. The protocol specified 12 participants
per SSA setting, and 48 trials were recorded for each setting.

\subsection{Recorded Command Use and Grasp Follow-up}

To characterize command use, we measured observed time in direct
control (L0), task execution (L3), and grasp teaching. Durations
were summed over consecutive samples in the same state,
separated by at most five seconds. For each task-enabled trial,
we calculated L3 time as a fraction of the combined observed
time in L0, L3, and teaching, then averaged these fractions
within each configuration. Stop, transition, and unknown-state
intervals were excluded. L3 time includes robot motion and
waiting.

Gaps longer than five seconds occurred in 47 of the 96 trials
and accounted for 39.7\% of the total first-to-last recorded
span. These gaps were excluded from duration calculations.
The time fractions therefore describe the observed portions
of the workflows.

To examine grasp reuse, we identified when previously missing
parameters became available and followed each object through
subsequent revisions within the same trial. Follow-up ended
at a recording gap longer than five seconds or at recording
end. Objects were counted separately within each trial.
Because parameters could propagate to several objects of the
same category, these object counts do not represent independent
human teaching actions.

We matched object names and current stored grasp parameters
to later plans. Task entry and corresponding object-matched
gripper closure provided evidence of attempted use. We also
identified subsequent L0 gripper closures associated with
these objects while grasp parameters were available. Physical
grasp and placement outcomes were not independently verified.

\subsection{Interview Analysis}
\label{sec:interviews}

Interview questions addressed configuration experience, command
strategies, and hypothetical task scenarios. Of 24 processed
interview records, 22 had attributable recordings; one lacked
a recording and one had an uncertain recording association.

Responses were coded for support, reuse, effort, information,
interference, familiarity, and task order. Coding considered
the surrounding question and answer, distinguishing reported
experience from proposed strategies, hypothetical situations,
and interviewer suggestions. Unclear or unsupported
interpretations were excluded.

Counts identify participants mentioning a category, once per
category. Categories overlap, and nonmention is not disagreement.
Strategy counts use the 21 interviews with an identifiable
strategy question. Interview and log identities could not be
linked reliably, so the sources provide complementary evidence
without confirming individual participants' reported strategies.

\section{Results}
\label{sec:results}

The results characterize combined L0/L3 use, subsequent
execution attempts with taught grasps, and participants'
reported considerations about command choice, teaching,
and feedback.

\subsection{Command Use and Reported Strategies}
\begin{figure*}[t]
\vspace*{6pt}
\centering
\begin{minipage}[t]{.32\textwidth}
\centering
\includegraphics[width=\linewidth]{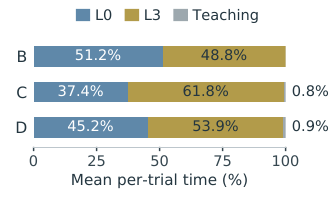}
\par\smallskip{\small (a) Command and teaching time.}
\end{minipage}\hfill
\begin{minipage}[t]{.32\textwidth}
\centering
\includegraphics[width=\linewidth]{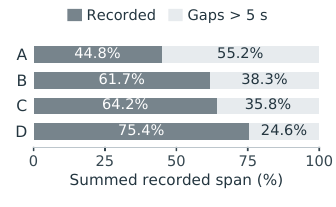}
\par\smallskip{\small (b) Recording coverage.}
\end{minipage}\hfill
\begin{minipage}[t]{.32\textwidth}
\centering
\includegraphics[width=\linewidth]{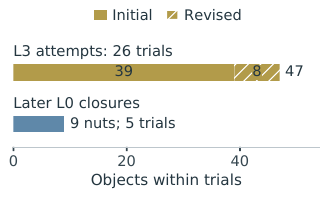}
\par\smallskip{\small (c) Grasp follow-up.}
\end{minipage}
\caption{Recorded workflows (24 trials per configuration). L0 is blue, L3 gold, and teaching gray. (a) Means of trial fractions using observed L0+L3+teaching time; stop, transitions, unknown states, and gaps are excluded. L3 includes motion and waiting. Teaching time covers the recorded teaching state; preceding direct alignment contributes additional acquisition effort. (b) Recorded intervals include stop and transitions; gaps exceed five seconds. (c) Counts are objects within trials. Hatched gold marks eight additional L3 attempt links after revisions. The nine nuts with later L0 closures are separate observations, with no same-object overlap in uninterrupted follow-up. Acquisition occurred in 18/24 C and 19/24 D trials. Counts do not measure physical success.}
\label{fig:recorded_command_use}
\end{figure*}

Both command levels were used in the recorded
portions of 67/72 task-enabled trials (Fig.~\ref{fig:recorded_command_use}a,b). Mean per-trial L3 time shares
were 48.8\% in B, 61.8\% in C, and 53.9\% in D.
Direct control therefore remained part of most task-enabled
workflows, and the configuration means did not show a
consistent increase in L3 time share as capabilities were
added. Some direct handling could be required for objects
without available grasps, so this co-occurrence alone does
not establish a preference for combining command levels.

\begin{figure*}[t]
\vspace*{6pt}
\centering
\begin{minipage}[t]{.32\textwidth}
\centering
\includegraphics[width=\linewidth]{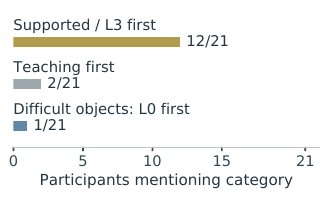}
\par\smallskip{\small (a) Reported command strategies.}
\end{minipage}\hfill
\begin{minipage}[t]{.32\textwidth}
\centering
\includegraphics[width=\linewidth]{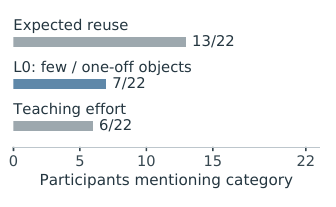}
\par\smallskip{\small (b) Teaching considerations.}
\end{minipage}\hfill
\begin{minipage}[t]{.32\textwidth}
\centering
\includegraphics[width=\linewidth]{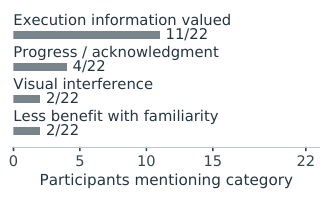}
\par\smallskip{\small (c) Feedback value and requests.}
\end{minipage}
\caption{Interview category counts, once per participant per category. Blue and gold indicate L0 and L3; gray denotes teaching or general feedback. Categories overlap, are not exhaustive, and do not measure observed strategy frequencies. (a) Two supported-first and one teaching-first responses followed interviewer suggestions. (b) Ten of the 13 reuse responses included hypothetical situations. (c) Requests for progress or acknowledgment concern desired additional feedback, distinct from reported value of existing information. Nonmention is not disagreement.}
\label{fig:interview_findings}
\end{figure*}

Interviewees reported or proposed L0/L3 strategies
(Fig.~\ref{fig:interview_findings}a).
Using L3 for supported objects first was the most commonly
described order (12/21), while 2/21 proposed teaching first
and 1/21 prioritized L0 for difficult objects. Two responses
favoring task commands first and one favoring teaching first
followed interviewer suggestions. One participant described
using L3 for blocks with stored grasps, teaching one nut for
reuse with the remaining nuts, and using L0 for the single
bolt. Other responses described clearing space, choosing nearby
objects, or using L0 direct control as a fallback. Some participants found L3 less effortful while
perceiving L0 as faster or remaining unsure about speed.
These reported strategies connect autonomy-level use to
execution support and task demands: participants described
combining human-guided movement at L0 with robot-planned
execution at L3 according to grasp availability, object
difficulty, and perceived effort and speed.

\subsection{Grasp Teaching and Subsequent Use}

Missing grasp parameters became available in
18/24 C trials and 19/24 D trials. Matched plans, task entry,
and corresponding gripper closure linked acquired or revised
parameters to attempts for 47 objects across 26 trials,
counting each object separately within each trial. Eight
of these 47 links were identified only after tracing later
revisions. Following only the initially acquired values
would therefore have missed some subsequent use. These
observations connect human-supplied grasp geometry with
robot grounding of existing skills during L3 task execution,
including after the stored parameters changed (Fig.~\ref{fig:recorded_command_use}c).

The logs recorded direct-control gripper closures
associated with nine nuts across five trials while grasp
parameters were available. Stored grasp information therefore
coexisted with subsequent L0 use. These observations show
why command use cannot be explained from grasp availability
alone. The logs do not establish whether autonomous execution
was feasible or whether L0 reflected preference, preparation,
or recovery.

In reported teaching tradeoffs (Fig.~\ref{fig:interview_findings}b), repeated reuse was
discussed in 13/22 interviews, 7/22 favored L0 for few or
one-off objects, and 6/22 described teaching effort. Ten of
the 13 reuse-related responses included hypothetical situations.
For example, one participant expected teaching to be worthwhile
for five or six similar objects but preferred direct handling
for three. Participants therefore related teaching's value
to expected reuse and acquisition effort. These responses
do not establish how much repetition would offset that effort.

\subsection{Perceived Value of Execution Feedback}

Interviews distinguished valued feedback from requests for
additional information (Fig.~\ref{fig:interview_findings}c). Execution information
was valued in 11/22 interviews, while 4/22 requested progress
or acknowledgment feedback. Participants described destination
indicators as reducing the need to consult a separate reference,
and next-action or state information as helping them follow
execution. One participant requested clearer acknowledgment
during pauses after spoken instructions. These responses
identify two needs: anticipating the robot's actions and
understanding what is happening while waiting. Participants
valued information that clarified intended actions and wanted
clearer feedback when execution state was uncertain.

Two participants reported overlap or apparent
displacement that made overlays difficult to interpret,
and two described less benefit from destination information
once they knew the task. One participant who had memorized
the destinations perceived little difference between C and D
but expected the displays to be more useful for a newcomer.
Additional overlays were therefore less useful to some
participants when they were difficult to interpret or
repeated information they already knew.

\section{Discussion and Limitations}
\subsection{Autonomy Levels, Teaching, and Feedback}

Autonomy levels describe command granularity, while teaching
supplies reusable execution knowledge and feedback supports
interpretation and supervision. Recorded workflows and interviews illustrate why these elements matter. Taught grasps entered later L3 attempts, including after revision, yet direct handling continued with stored parameters. Availability therefore does not establish feasible execution or explain a particular intervention. Interfaces should expose grasp support and proposed execution while retaining direct correction.

Interview responses related teaching to anticipated reuse and effort, and feedback to information needs, interference, and familiarity. These findings suggest presenting information relevant to the operator's current uncertainty. They establish neither a repetition threshold for teaching nor a measured benefit of overlays.

\subsection{Evidence Boundaries}
One robot, a structured planar scene, cumulative capability bundles, and departures from planned ordering limit generality and feature attribution. The 96 trials contain 23 verified complete A--D log identities; two partial identities were not merged, precluding a 24-participant paired analysis. The analyzed workflows establish L0/L3 use, not an experimental comparison of all four command levels.

Recording gaps obscure activity and censor grasp follow-up. Attempt counts distinguish plan inclusion, task entry, and gripper closure from physical grasp or placement success. Copied parameters, objects already marked as placed, and incomplete follow-up prevent interpreting all parameter receivers as future handling opportunities. Observed time fractions do not measure work completed or full-workflow efficiency.

Transcription uncertainty, conflicting source entries, prompting, hypothetical contexts, and attribution exclusions limit interview interpretation. Overlapping categories describe the available responses, not population prevalence or preference rankings. Interview and log identities could not be linked reliably.  Registration accuracy and command latency were not measured; offline checks do not establish physical performance.

\section{Conclusion}
We organize the command dimension of the semantic interface
into four autonomy levels and integrate these commands with
grasp teaching and visual execution feedback in SHARE. In the recorded workflows, direct control and task execution commonly co-occurred. Acquired grasp information entered later task attempts, including after revision, while direct handling continued with stored support. Interviews related teaching to expected reuse and effort, and feedback to information needs and familiarity. Together, these findings inform semantic interfaces that
support commanding, teaching, and supervising robots while
accounting for available execution knowledge.

\section*{Acknowledgment}
The authors thank Siyu Li, Yangshan Liu, Kaida Xu, and Zijia Liu
for their help in organizing the user study, including contacting
participants, guiding participants through the training process,
hosting the study sessions, and collecting data during these sessions.

\bibliographystyle{IEEEtran}
\bibliography{autonomy_references}
\end{document}